# MetaCAM++ for Learned Aggregation of Class Activation Maps in Fetal Ultrasound and Natural Image Classification: Algorithm Development and Validation

Youssef Megahed[3,4], Alibek Kruglikov[3,4], Shinena Xiang[3,5], Steve Hawken[1,2,4,6], Mark C. Walker[2,3,4,7], Christine M. Armour[3,4,8], Kevin Dick[1,3,4]

[1] Department of Systems and Computer Engineering, Carleton University, Ottawa, Ontario, Canada
[2] Ottawa Hospital Research Institute, Ottawa, Ontario, Canada
[3] Better Outcomes Registry & Network (BORN) Ontario, Ottawa, Ontario, Canada
[4] CHEO Research Institute, Ottawa, Ontario, Canada
[5] University of Waterloo, Waterloo, Ontario, Canada
[6] School of Epidemiology and Public Health, University of Ottawa, Ottawa, Ontario, Canada
[7] Department of Obstetrics and Gynecology, University of Ottawa, Ottawa, Ontario, Canada
[8] Department of Pediatrics, University of Ottawa, Ottawa, Canada

## Abstract

**Background:** Class activation maps (CAMs) are widely used to interpret image classifiers, including those developed for medical imaging. However, different methods can highlight different regions for the same image and target class, complicating the selection of an explanation method. MetaCAM combined several CAMs through a top-k% pixel consensus tuned per image against a perturbation-based faithfulness score. Whether learned aggregation improves faithfulness on previously unseen images remains uncertain.

**Objective:** This study aimed to develop MetaCAM++, a learned aggregator of CAMs trained using a differentiable perturbation-based objective, and to evaluate its explanation faithfulness relative to individual attribution methods across classifier architectures on fetal ultrasound and natural images.

**Methods:** The CAM Aggregator Network (CAN) combines 14 normalized component attribution maps through per-map embeddings, cross-map attention, and per-location gating. CAN was fitted with the classifier frozen using a differentiable surrogate of a local-mean variant of Remove and Debias (ROAD). Evaluation included 5271 fetal ultrasound images from 896 patients in the official patient-disjoint *FETAL_PLANES_DB* test split and 10,000 ImageNetV2 matched-frequency images. The primary outcome was the paired mean ROAD difference relative to the highest-scoring reference component on each evaluation set, with 95% bootstrap CIs. Ultrasound configuration and run selection were examined retrospectively. Insertion and deletion were secondary outcomes.

**Results:** On ImageNetV2, MetaCAM++ exceeded the best single CAM for 1 of 6 backbones (EfficientNet-B3: ROAD 0.0573 vs 0.0466; paired difference +0.0107, 95% CI +0.0091 to +0.0122) and was lower for the other 5 (differences −0.0020 to −0.0617− −). On fetal ultrasound, MetaCAM++ had a higher mean ROAD than the best single CAM for 4 of 6 backbones, DenseNet-161 tied, and Swin-T was lower.

**Conclusions:** MetaCAM++ did not consistently improve perturbation-based explanation faithfulness across classifiers. Observed differences were sensitive to the evaluation metric, training run, and imaging modality. These findings highlight the importance of controlling explanation-generation procedures, model selection, and evaluation metrics when assessing learned attribution methods for medical imaging. Clinical usefulness and anatomical localization remain unestablished.

# Introduction

## Background

Saliency maps are widely used to inspect the image regions associated with a classifier's output for a specified target class. Class activation maps (CAMs) are commonly used for convolutional neural networks and have also been adapted to vision transformers [1,2,3]. However, different attribution methods can produce substantially different spatial explanations for the same image and target class. Gradient-weighted [2,4,5], elementwise [6,7], perturbation-based [8,9], and principal-component [10] variants differ in how they assign relevance to image regions, and their relative performance can vary with the image, target class, network, and evaluation criterion [11]. This variability complicates the selection of an explanation method for a new classifier or imaging application. In medical imaging, where saliency maps may be examined for evidence that a classifier relies on clinically plausible image features, disagreement between methods can complicate interpretation.

MetaCAM addressed disagreement between attribution methods through an ensemble-based approach [12]. It sums the normalized maps of a chosen set of CAMs, keeps the top-k% of summed activations as a pixel consensus, and selects k per image using the Remove and Debias (ROAD) perturbation score [13]. A systematic inclusion and exclusion study, summarized by a Cumulative Residual Effect analysis, selects the CAM set. The aggregation rule contains no learnable parameters, and its image-specific threshold selection requires repeated perturbation evaluations. The original study also identified the need to reconsider the selected combination of CAMs when applying the approach in new domains [12]. These characteristics motivate investigating whether a learned aggregation function can combine component maps without an image-specific threshold search.

Learning to generate explanations from classifier responses has been investigated in previous work. Dabkowski and Gal [14] trained a masking model to identify salient image regions through their effects on classifier outputs, enabling explanations to be generated for previously unseen images. Fong et al [15] investigated the optimization of smooth perturbation masks under constraints on the area of the perturbed region. These approaches illustrate how classifier responses can provide a learning or optimization signal for visual explanations. MetaCAM++ investigates a related question concerning whether a network can learn to combine multiple precomputed attribution maps through interactions between methods and spatially varying weights.

Fetal ultrasound plane classification provides a medical imaging application in which to examine these questions. The task involves distinguishing images of different anatomical regions and other image categories acquired during routine examinations [16,17]. An explanation method may highlight spatially coherent regions while providing limited evidence about the sensitivity of the classifier to those regions. Conversely, an explanation that performs well under a perturbation-based metric may provide limited information about anatomical correspondence. Evaluating learned aggregation in this setting can help characterize its behavior across medical image classifiers while distinguishing quantitative faithfulness from anatomical localization and clinical usefulness.

## Study Objectives

MetaCAM++ uses a CAM Aggregator Network (CAN) to learn a spatially varying combination of component attribution maps. CAN is fitted with the classifier frozen using a differentiable surrogate of a local-mean variant of ROAD. Once the component maps have been computed, aggregation requires a single forward pass through CAN, without an image-specific threshold search. Because the fitting objective is closely related to the primary evaluation metric, assessment on images excluded from CAN fitting and comparison across complementary evaluation metrics are important.

This study aimed to develop MetaCAM++ and evaluate its perturbation-based explanation faithfulness relative to individual attribution methods across multiple classifier architectures. We examined performance on independently collected natural images and on the patient-disjoint test split of a public fetal ultrasound plane classification dataset. We also examined the relationship between in-sample and evaluation-set performance, the sensitivity of ultrasound results to configuration and run selection, and agreement between ROAD, insertion, and deletion metrics.

# Methods

## Study Design

This was a methods development and evaluation study using publicly available image datasets. Results are organized into 4 protocols that differ in whether the explained images were also used to fit the aggregator or to choose its configuration (Table 1). Protocols P3 (ImageNetV2) and P4 (fetal ultrasound test split) used images excluded from CAN fitting. P3 evaluated previously fitted CAN checkpoints on an independently collected natural-image dataset, without additional fitting or configuration selection on ImageNetV2. P4 evaluated CAN on an official patient-disjoint ultrasound test split.

Protocols P1 and P2 (ImageNet validation images) used the same images for aggregator fitting, configuration selection, and scoring on the same images. They are reported in Supplementary Material (Table S1) as descriptions of fit, not of generalization. The ImageNet protocols additionally differed in the source of the component maps used during CAN fitting and evaluation, as described below.

**Table 1.** Reporting protocols. In every protocol the explained class is the ground-truth label, no correct-prediction filter is applied, and every image in the set is scored.

| Protocol | Images explained, n | CAN fitting | CAN configuration choice | Scoring | Classifiers |
| --- | --- | --- | --- | --- | --- |
| P1, ImageNet validation subset[a] | 2000 (seeded random subset of the 50,000 ImageNet validation images) | Same 2000 images | Highest ROAD on the same 2000 images | Same 2000 images (in-sample) | 7 ImageNet-pretrained CNNs, frozen |
| P2, full ImageNet validation set[a] | 50,000 | Same 50,000 images | Highest ROAD on the same 50,000 images | Same 50,000 images (in-sample) | 7 ImageNet-pretrained CNNs and transformers, frozen |
| P3, ImageNetV2 matched-frequency | 10,000 (10 per class) | None (P2 CAN loaded unchanged) | None on ImageNetV2 (made in P2) | 10,000 ImageNetV2 images (held out from CAN fitting) | 6 reported |
| P4, FETAL_PLANES_DB official test split | 5271 (896 patients) | 6162 official training images (762 patients) | Epoch: ROAD on 967 held-out training images (134 patients); configuration: see Supplementary Material | 5271 test images, patient-disjoint from all training | 6 reported, fine-tuned for 6 planes |

[a]In-sample protocols, reported in Supplementary Material only. The 2000 P1 images are the first 2000 of the P2 permutation.

## Datasets

The ImageNet ILSVRC-2012 validation set contains 50,000 images in 1000 classes [18]. P1 used a seeded random subset of 2000 of these images, corresponding to the first 2000 images of the seeded permutation used in P2. ImageNetV2 is an independently collected test set for ImageNet classifiers [19]. We used the matched-frequency variant (10,000 images, 10 per class), with labels taken from its class folders.

*FETAL_PLANES_DB* contains 12,400 routinely acquired maternal-fetal ultrasound images from 1792 patients at 2 hospitals, labeled by an expert clinician into 6 classes (fetal abdomen, fetal brain, fetal femur, fetal thorax, maternal cervix, and other), with an official patient-level training/test split [16,17]. The official training split contained 7129 images from 896 patients, and the official test split contained 5271 images from 896 different patients. Separate patient-level partitions of the official training split were used for classifier development and CAN development. The class distributions and sample sizes for each partition are provided in Table S5 in Supplementary Material.

All images were resized to 256 pixels on the short side and center-cropped to $224 \times 224$ pixels before normalization.

## Classifiers

The ImageNet protocols used frozen ImageNet-pretrained ResNet-50 [20], DenseNet-121 and DenseNet-161 [21], EfficientNet-B0 and EfficientNet-B3 [22], and Swin-T and Swin-B [23] models from the PyTorch Image Models library [24].

For fetal ultrasound, each evaluated backbone was fine-tuned for 6-class plane classification on 6251 official training images from 762 patients using AdamW [25], a learning rate of $1 \times 10^{-4}$, class-weighted cross-entropy, flips and small affine augmentation, and 50 epochs of training. For the evaluated ultrasound explanation analyses, the classifier checkpoint used to generate component maps corresponded to the epoch with the highest macro-F1 on a patient-disjoint validation split (878 images, 134 patients). The selected epochs and corresponding validation performance are reported in Table S4 in Supplementary Material.

## Component Maps

The CAN input consisted of 14 component attribution maps per image. For methods requiring a target class, the ground-truth label was used irrespective of the classifier's predicted class. The component methods included Grad-CAM [2], Grad-CAM++ [4], HiResCAM [6], XGrad-CAM [5], LayerCAM [7], Eigen-CAM and its gradient-weighted variant [10], element-wise Grad-CAM [3], FullGrad [26], Integrated Gradients [27], Poly-CAM [28], two additional gradient-based variants implemented in the code base (FG-CAM [29] and BroCAM), and a stochastic component labeled RandomCAM.

For layer-based methods, the implementation used the last convolutional block or the last Swin block with a token-to-grid reshape, as applicable. RandomCAM randomly selected and applied Grad-CAM, Grad-CAM++, or HiResCAM on each call. It therefore sampled from methods already represented in the component set and did not provide a random-saliency control. Each map was passed through a rectified linear unit, min-max normalized to [0, 1], and cached once per image. If an attribution method failed for an image, the corresponding input channel was filled with zeros. For ImageNet CAN fitting, the component maps were generated using EfficientNet-B3 and shared across backbones. For ImageNetV2 evaluation, component maps were recomputed for each backbone.

## CAM Aggregator Network

The CAN maps a stack of 14 component attribution maps, each measuring $224 \times 224$ pixels, to a single aggregated map of the same size (Figure 1). It bilinearly downsamples the stack to $14 \times 14$ and embeds each map with its own $1 \times 1$ convolution into $d$ channels. It then applies 2-head self-attention across the component maps independently at each spatial location and refines each map's features with $L$ shared $3 \times 3$ convolutions. The concatenated features are used to calculate location-specific SoftMax weights across the 14 components. A weighted sum of the component features is then formed at each location. Finally, the aggregated features are projected to 1 channel, upsampled to $224 \times 224$, and transformed using a sigmoid function.

Embedding widths $d$ of 32, 64, or 128 and $L$ of 2 or 3 refinement layers were explored, giving 29,935 to 390,031 CAN parameters. The component attribution maps were precomputed, and only the CAN parameters were updated during fitting.

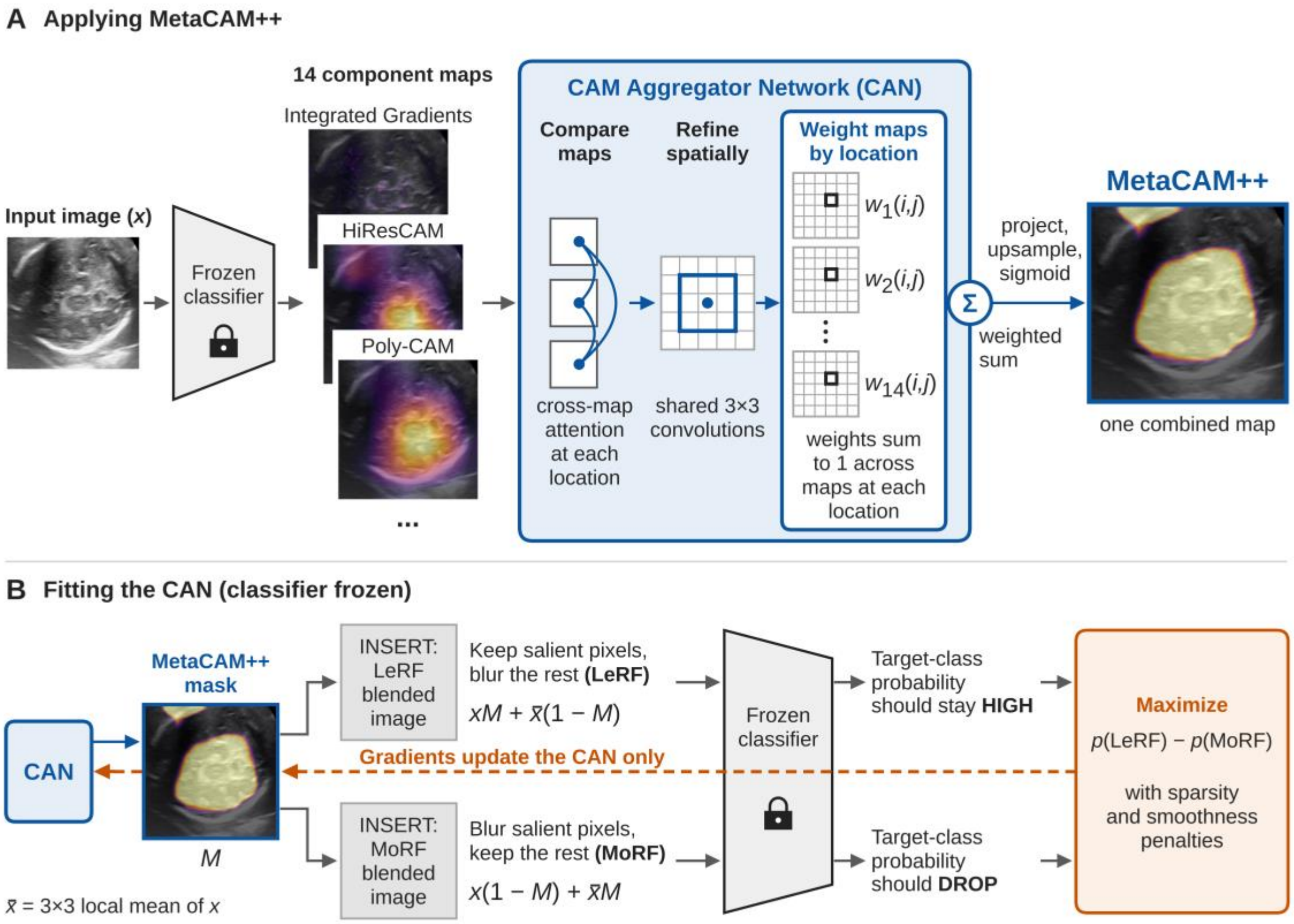

**Figure 1.** Overview of MetaCAM++. (A) Fourteen class activation maps (CAMs) and related attribution maps are computed for the ground-truth class using a frozen classifier. The CAM Aggregator Network (CAN) learns location-specific weights and combines the refined map features into one map. Grids are schematic. (B) CAN fitting. The mask $M$ blends image $x$ with its $3 \times 3$ local mean $\bar{x}$, replacing the least relevant (LeRF, least relevant first) or most relevant (MoRF, most relevant first) pixels. Only the CAN is updated.

## Training Objective

The CAN was fitted with the classifier parameters frozen. For an input image $x$, the predicted soft mask $M$ was used to blend the original image with its $3 \times 3$ local mean $\bar{x}$. The most relevant first (MoRF) and least relevant first (LeRF) perturbed images were defined as follows:

$$x_{\text{MoRF}} = x \odot (1 - M) + \bar{x} \odot M \tag{1}$$

$$x_{\text{LeRF}} = x \odot M + \bar{x} \odot (1 - M) \tag{2}$$

where $\odot$ denotes element-wise multiplication. For the ground-truth class $c$ CAN was trained to minimize

$$\mathcal{L} = -[p_c(x_{\text{LeRF}}) - p_c(x_{\text{MoRF}})] + 0.05 \text{ mean}(M) + 0.005 \text{ TV}(M) \tag{3}$$

where $p_c$ denotes the frozen classifier's target-class probability and $TV$ denotes total variation. The final 2 terms penalize mask area and spatial variation, respectively. The training objective uses continuous mask values, whereas evaluation ranks pixels and perturbs fixed proportions of the image.

The sigmoid logit-scaling factor was increased from 1 to 10 during training. Optimization used AdamW with weight decay $1 \times 10^{-4}$, batch size 32 (64 in some P1 runs), a linear warm-up followed by cosine decay, and 200 to 400 epochs.

## Evaluation Metrics

The primary metric was a local-mean variant of ROAD, adapted from the perturbation-based evaluation proposed by Rong et al [13]. For each image and map, the top (MoRF) or bottom (LeRF) 20%, 40%, 60%, or 80% of pixels by saliency were replaced with their $3 \times 3$ local mean calculated from the clean image. The score for each image was the mean difference between the ground-truth class probabilities under LeRF and MoRF across the 4 perturbation levels:

$$\mathrm{ROAD}_{\mathrm{LM}}(x, A) = \frac{1}{4} \sum_{q \in \{0.2, 0.4, 0.6, 0.8\}} \left[ p_c\left(x_{\mathrm{LeRF}}^{q,A}\right) - p_c\left(x_{\mathrm{MoRF}}^{q,A}\right) \right]$$

(4)

where $A$ is the attribution map and $q$ is the proportion of pixels perturbed. Higher values indicate greater separation between the classifier responses to the least and most salient regions under this perturbation procedure. Negative values indicate that perturbing the least salient regions produced a lower mean target-class probability than perturbing the most salient regions.

The implementation differs from the ROAD procedure used in MetaCAM [12] by replacing pixels with their local mean instead of using noisy linear imputation and by omitting the factor of one-half in the probability contrast. The resulting scores are therefore not directly comparable with those previously reported for MetaCAM. These differences are summarized in Note S3 in Supplementary Material. Throughout this study, ROAD refers to this local-mean variant unless otherwise specified.

Insertion and deletion areas under the curve (AUCs) [30] were computed in the same runs as secondary outcomes. These analyses used 100 perturbation steps, a Gaussian-blur baseline ($11 \times 11$ kernel, $\sigma=5$), and normalized trapezoidal integration. Higher insertion AUC and lower deletion AUC favor the explanation method being evaluated. Insertion and deletion were included to examine whether the relative performance of the attribution methods was consistent under perturbation procedures that differed from the CAN fitting objective.

Fetal plane classification was evaluated separately with accuracy, balanced accuracy, and macro-F1.

## Hyperparameter Selection

For each backbone, CAN was trained under up to 25 combinations of embedding width, refinement depth, and learning rate. A configuration was defined by its hyperparameter combination, whereas a run represented an individual training instance of that configuration. Some configurations were evaluated in multiple runs.

In P1 and P2, the reported configuration was the one with the highest ROAD on the same images. P3 used the P2 checkpoint of each backbone unchanged (Table S2 in Supplementary Material), with no fitting or configuration choice on ImageNetV2.

In P4, CAN was fitted on 6162 official training images (762 patients), and within each run the checkpoint was chosen by ROAD on a patient-level hold-out of 967 training images (134 patients) evaluated every 20 epochs. Validation-selected alternatives are reported alongside the selected configurations in Table 3.

## Statistical Analysis

Per-image ROAD scores were recorded for MetaCAM++ and the reference attribution methods. Pairing was checked by reconstructing the image ordering of each evaluation loader (Note S1 in Supplementary Material). For P3 and P4, the reference was selected separately for each backbone using the highest mean ROAD among the eligible individual component methods on the corresponding evaluation set. When multiple methods were tied at the displayed precision of 4 decimal places, the highest-scoring named method was used for the paired analysis. The identities of the reference methods and the highest-scoring evaluated methods are provided in Table S7 in Supplementary Material.

This selection procedure provides a retrospective benchmark in which the reference method is chosen using evaluation-set performance. It may favor the reference relative to selecting a method before evaluation on unseen images. The paired analyses condition on the selected reference and do not account for uncertainty in its selection.

For each backbone, the primary effect estimate was the arithmetic mean of the paired per-image ROAD differences, calculated as MetaCAM++ minus the reference attribution method. Positive differences favor MetaCAM++. We calculated 95% percentile bootstrap CIs using 10,000 paired image-level resamples. For ImageNetV2, we also report the proportion of images on which MetaCAM++ scored higher. Classifier performance metrics were summarized using 95% percentile bootstrap CIs based on 2000 image-level resamples. Each reported comparison was conditional on a single fitted CAN checkpoint and its selected reference. The CIs therefore quantify sampling variation across images and exclude uncertainty arising from repeated training, configuration selection, and reference selection.

## Ethical Considerations

This study was a secondary analysis of publicly available image datasets, including ImageNet [18], ImageNetV2 [19], and *FETAL_PLANES_DB* [16,17]. The fetal ultrasound data were deidentified and released under a Creative Commons Attribution 4.0 International license [17]. No new data were collected, and there was no interaction with human participants.

# Results

## Held-Out Natural Images

Applied unchanged to ImageNetV2, the CANs fitted on the ImageNet validation set achieved a higher mean ROAD than the reference attribution method for EfficientNet-B3 only (0.0573 vs 0.0466; paired difference +0.0107, 95% CI +0.0091 to +0.0122). MetaCAM++ scored higher on 55.3% of those images (Table 2 and Figure 2).

For EfficientNet-B0 and ResNet-50, the difference was small but favored the reference method (−0.0020 and −0.0033, respectively). The upper bound of the unadjusted EfficientNet-B0 CI was −0.00003. The deficit was larger for DenseNet-121 (−0.0125) and DenseNet-161 (−0.0254). For Swin-T, MetaCAM++ had a negative mean ROAD (−0.0150), indicating that the mean target-class probability was lower after perturbation of the least salient pixels than after perturbation of the most salient pixels. The paired difference relative to Integrated Gradients was −0.0617 (95% CI −0.0650 to −0.0584).

Insertion and deletion AUCs were directionally consistent with the ROAD comparisons across all backbones, favoring MetaCAM++ only for EfficientNet-B3 (insertion +0.0154; deletion −0.0102; Table S6 in Supplementary Material).

**Table 2.** Explanation faithfulness on ImageNetV2 (matched-frequency, n=10,000 images; protocol P3). CAM Aggregator Network checkpoints fitted on the full ImageNet validation set were applied unchanged.

| Backbone | Best single CAM[a] | Best single CAM ROAD | MetaCAM++ ROAD | Relative change | Paired difference (95% CI)[b] | Images where MetaCAM++ is higher, % |
| --- | --- | --- | --- | --- | --- | --- |
| EfficientNet-B3 | Grad-CAM, Poly-CAM | 0.0466 | 0.0573 | +23.0% | +0.0107 (+0.0091 to +0.0122) | 55.3 |
| EfficientNet-B0 | Element-wise Grad-CAM | 0.0808 | 0.0788 | −2.5% | −0.0020 (−0.0039 to −0.00003) | 48.7 |
| DenseNet-161 | Element-wise Grad-CAM | 0.0677 | 0.0424 | −37.4% | −0.0254 (−0.0277 to −0.0231) | 38.6 |
| DenseNet-121 | FullGrad, HiResCAM | 0.0695 | 0.0570 | −18.0% | −0.0125 (−0.0141 to −0.0110) | 43.0 |
| ResNet-50 | Grad-CAM, Element-wise Grad-CAM, Poly-CAM, XGrad-CAM | 0.1014 | 0.0981 | −3.2% | −0.0033 (−0.0051 to −0.0015) | 45.3 |
| Swin-T | Integrated Gradients | 0.0467 | −0.0150 | −132.1% | −0.0617 (−0.0650 to −0.0584) | 33.5 |

[a] Method(s) with the highest mean ROAD among the single CAMs; several names indicate ties to 4 decimals. ROAD: Remove and Debias, local-mean variant (most- and least-relevant-first perturbation of 20%, 40%, 60% and 80% of pixels with $3 \times 3$ local-mean replacement); higher values indicate more faithful explanations.

[b] Mean per-image difference (MetaCAM++ minus the highest-scoring named single CAM) on identical images, with a 95% percentile bootstrap CI over images (10,000 resamples); positive values favor MetaCAM++.

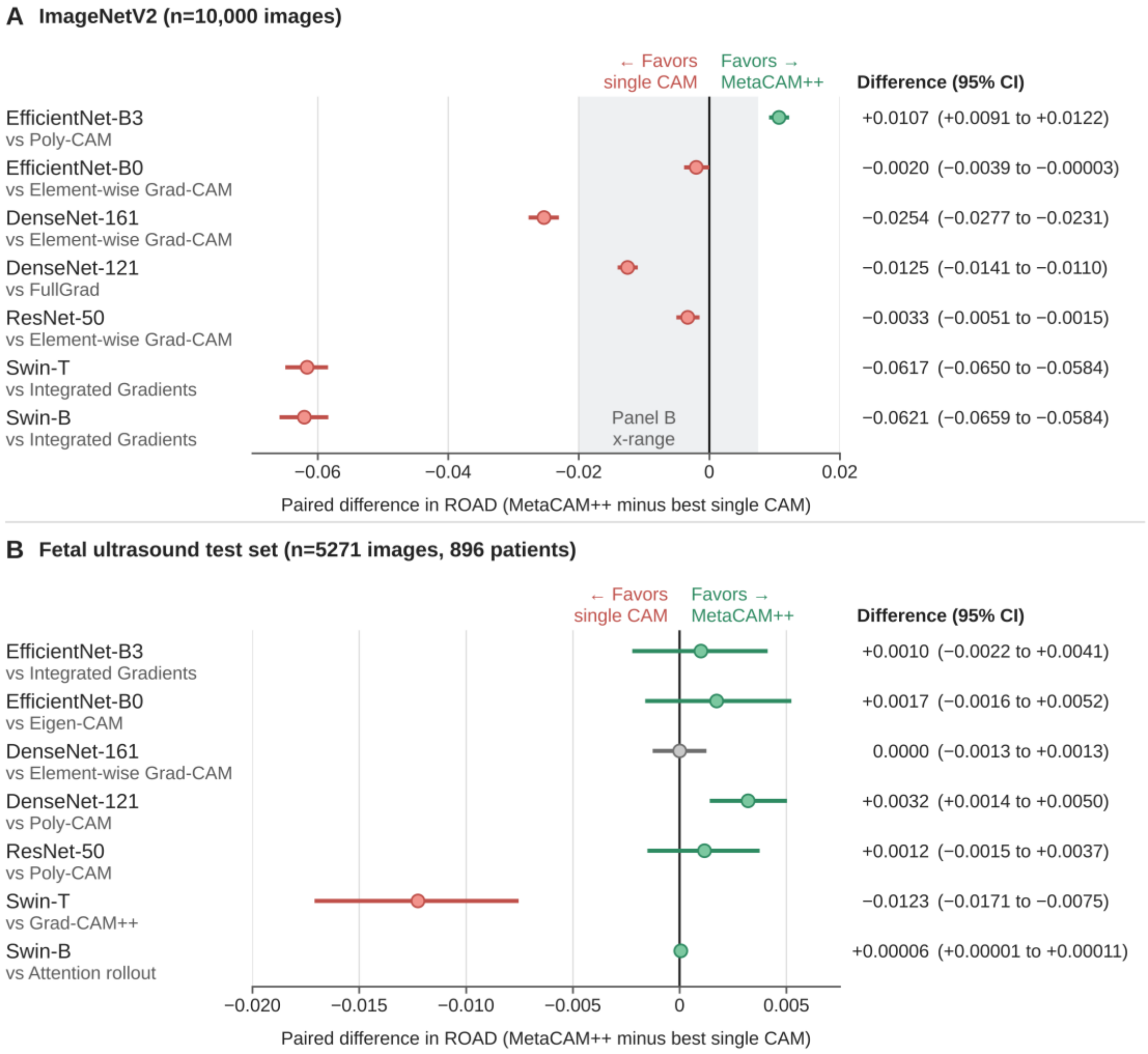

**Figure 2.** Held-out explanation faithfulness of MetaCAM++. Points show mean paired differences in Remove and Debias (ROAD) score, MetaCAM++ minus the best single class activation map (CAM). Color shows only the direction of the point estimate (green, favors MetaCAM++; red, favors the single CAM; gray, 0.0000), not whether the difference is statistically clear. Bars are 95% percentile bootstrap CIs over images (10,000 resamples). Shading in A marks the range of B. Swin-B estimates are exploratory and are excluded from the primary comparisons in Tables 2 and 3.

## Held-Out Fetal Ultrasound

On the official test split, using the selected CAN training runs, MetaCAM++ had a higher mean ROAD than the reference attribution method for EfficientNet-B3, EfficientNet-B0, DenseNet-121, and ResNet-50 (Table 3 and Figure 2). Among these positive differences, the unadjusted image-level CI excluded zero only for DenseNet-121 (0.0215 vs 0.0183; +0.0032, 95% CI +0.0014 to +0.0050).

For EfficientNet-B3 (+0.0010, 95% CI −0.0022− to +0.0041), EfficientNet-B0 (+0.0017, 95% CI −0.0016− to +0.0052), and ResNet-50 (+0.0012, 95% CI −0.0015− to +0.0037), the CIs included zero. DenseNet-161 had the same mean ROAD as element-wise Grad-CAM at the reported precision (0.0288 vs 0.0288). Swin-T had a lower mean ROAD than Grad-CAM++ (−0.0036 vs− 0.0087; −0.0123−, 95% CI −0.0171 to −0.0075− −).

Insertion and deletion AUCs gave mixed results (Table S6 in Supplementary Material). For EfficientNet-B3, MetaCAM++ improved both insertion (+0.0099, 95% CI +0.0060 to +0.0139) and deletion (−0.0673−, 95% CI −0.0720 to −0.0626). EfficientNet-B0 and Swin-T had higher insertion AUCs (+0.0274 and +0.0194, respectively) but also higher, less favorable deletion AUCs (+0.0205 and +0.0845, respectively). DenseNet-121 had a lower insertion AUC (−0.0141) and a slightly more favorable deletion AUC (−0.0038). DenseNet-161 performed worse on both measures. For ResNet-50, the insertion difference was +0.0020 (95% CI −0.0004 to +0.0043), whereas the deletion difference was +0.0046 (95% CI +0.0016 to +0.0076).

These findings describe the behavior of explanations for fetal-plane classification under the evaluated perturbation procedures. They do not establish anatomical localization.

**Table 3.** Explanation faithfulness for fetal ultrasound plane classification on the official FETAL_PLANES_DB test split (n=5271 images; protocol P4).

| Backbone | Best single CAM[a] | Best single CAM ROAD | MetaCAM++ ROAD | Relative change | Paired difference (95% CI)[b] | Validation-selected configuration: paired difference (95% CI) |
|---|---|---|---|---|---|---|
| EfficientNet-B3 | Integrated Gradients | 0.0052 | 0.0062 | +19.2% | +0.0010 (−0.0022 to +0.0041) | +0.0010 (−0.0022 to +0.0041) |
| EfficientNet-B0 | Eigen-CAM | 0.0095 | 0.0113 | +18.1% | +0.0017 (−0.0016 to +0.0052) | +0.0005 (−0.0018 to +0.0029) |
| DenseNet-161 | Element-wise Grad-CAM | 0.0288 | 0.0288 | +0.0% | 0.0000 (−0.0013 to +0.0013) | 0.0000 (−0.0013 to +0.0013) |
| DenseNet-121 | Poly-CAM, Grad-CAM | 0.0183 | 0.0215 | +17.5% | +0.0032 (+0.0014 to +0.0050) | +0.0014 (−0.0001 to +0.0029) |
| ResNet-50 | Poly-CAM, Grad-CAM, XGrad-CAM, Element-wise Grad-CAM | 0.0167 | 0.0179 | +6.9% | +0.0012 (−0.0015 to +0.0037) | +0.0012 (−0.0015 to +0.0037) |
| Swin-T | Grad-CAM++ | 0.0087 | −0.0036 | −140.9% | −0.0123 (−0.0171 to −0.0075) | −0.0136 (−0.0186 to −0.0088) |

[a]As in Table 2. ROAD: Remove and Debias, local-mean variant (most- and least-relevant-first perturbation of 20%, 40%, 60% and 80% of pixels with $3 \times 3$ local-mean replacement); higher values indicate more faithful explanations.
[b]As in Table 2, for the reported CAM Aggregator Network configuration.

**Table 4.** Fetal plane classification performance of fine-tuned classifiers (epoch 50) on the official *FETAL_PLANES_DB* test split (n=5271 images).

| Backbone | Test accuracy (95% CI)[a] | Test balanced accuracy (95% CI)[a] | Test macro-F1 (95% CI)[a] | Validation macro-F1, final epoch | Validation macro-F1, epoch used for CAMs (epoch) |
|---|---|---|---|---|---|
| EfficientNet-B3 | 0.938 (0.931-0.944) | 0.950 (0.943-0.956) | 0.932 (0.925-0.939) | 0.937 | 0.946 (6) |
| EfficientNet-B0 | 0.946 (0.940-0.952) | 0.954 (0.947-0.960) | 0.942 (0.935-0.948) | 0.940 | 0.954 (12) |
| DenseNet-161 | 0.946 (0.939-0.952) | 0.955 (0.949-0.961) | 0.941 (0.934-0.948) | 0.939 | 0.947 (12) |
| DenseNet-121 | 0.949 (0.944-0.955) | 0.952 (0.945-0.959) | 0.944 (0.938-0.951) | 0.939 | 0.952 (15) |
| ResNet-50 | N/A | N/A | N/A | N/A | 0.932 (35) |
| Swin-T | 0.948 (0.942-0.954) | 0.955 (0.949-0.961) | 0.943 (0.936-0.949) | 0.942 | 0.942 (49) |
| Swin-B | 0.951 (0.945-0.957) | 0.959 (0.953-0.964) | 0.946 (0.939-0.952) | 0.947 | 0.947 (37) |

[a]95% CIs: percentile bootstrap over test images (2000 resamples). Validation: 878 images from 134 patients. N/A indicates unavailable verified final-epoch metrics.

## Qualitative Behavior

Figure 3 shows ImageNetV2 examples for ResNet-50, selected near the 90th, 50th, and 10th percentiles of the per-image ROAD difference among the eligible visualization cases. Figure 4 shows fetal ultrasound examples for DenseNet-121, chosen by the same percentile-based rule. In these examples, MetaCAM++ frequently produced visually near-binary masks, whereas the reference attribution maps generally exhibited more gradual variation in relevance.

In the exploratory analysis of the first 500 ImageNetV2 images per backbone, the median proportions of pixels within 1% of the map's range from its maximum were 38.5% for ResNet-50 and 40.9% for DenseNet-121, compared with at most 0.04% for the reference maps (Note S2 in Supplementary Material). Both proportions exceeded the lowest MoRF perturbation fraction of 20%. Consequently, small numerical differences within these near-maximum regions could affect the pixels selected for perturbation.

For three ResNet-50 examples recomputed on a different computing platform, absolute differences from the recorded ROAD scores reached 0.045 for MetaCAM++ and 0.013 for the reference method. These observations were limited to the examined examples and do not establish the magnitude of numerical variability across the full evaluation set.

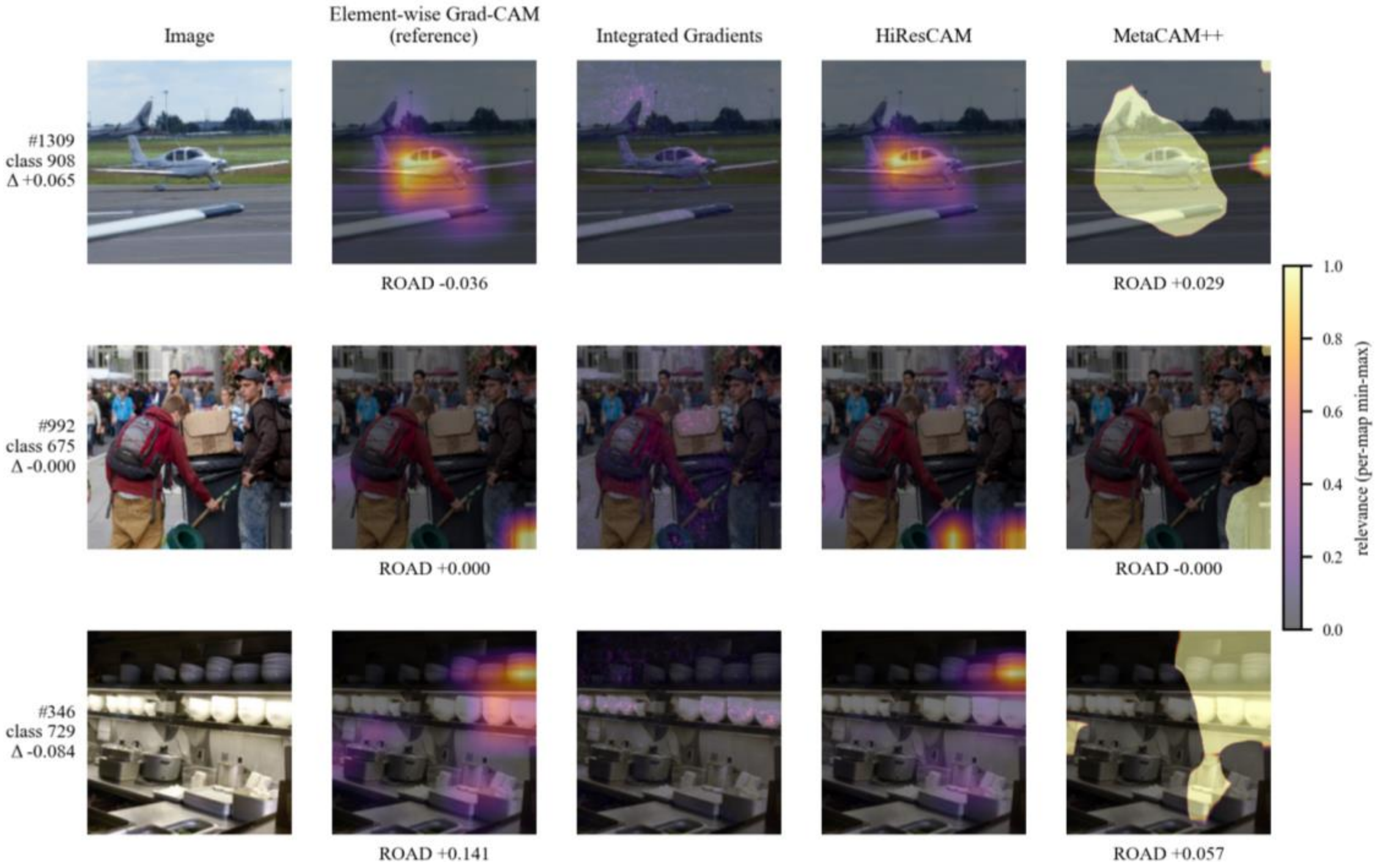

**Figure 3.** ImageNetV2 examples for ResNet-50 (protocol P3). Rows show the images whose per-image ROAD difference (MetaCAM++ minus element-wise Grad-CAM, the best single class activation map) is closest to the 90th, 50th, and 10th percentile among the 9,890 images where at least one of the two maps has nonzero ROAD (110 images where both are exactly 0, because the classifier's confidence is saturated, are excluded): a favorable, a typical, and an unfavorable case.

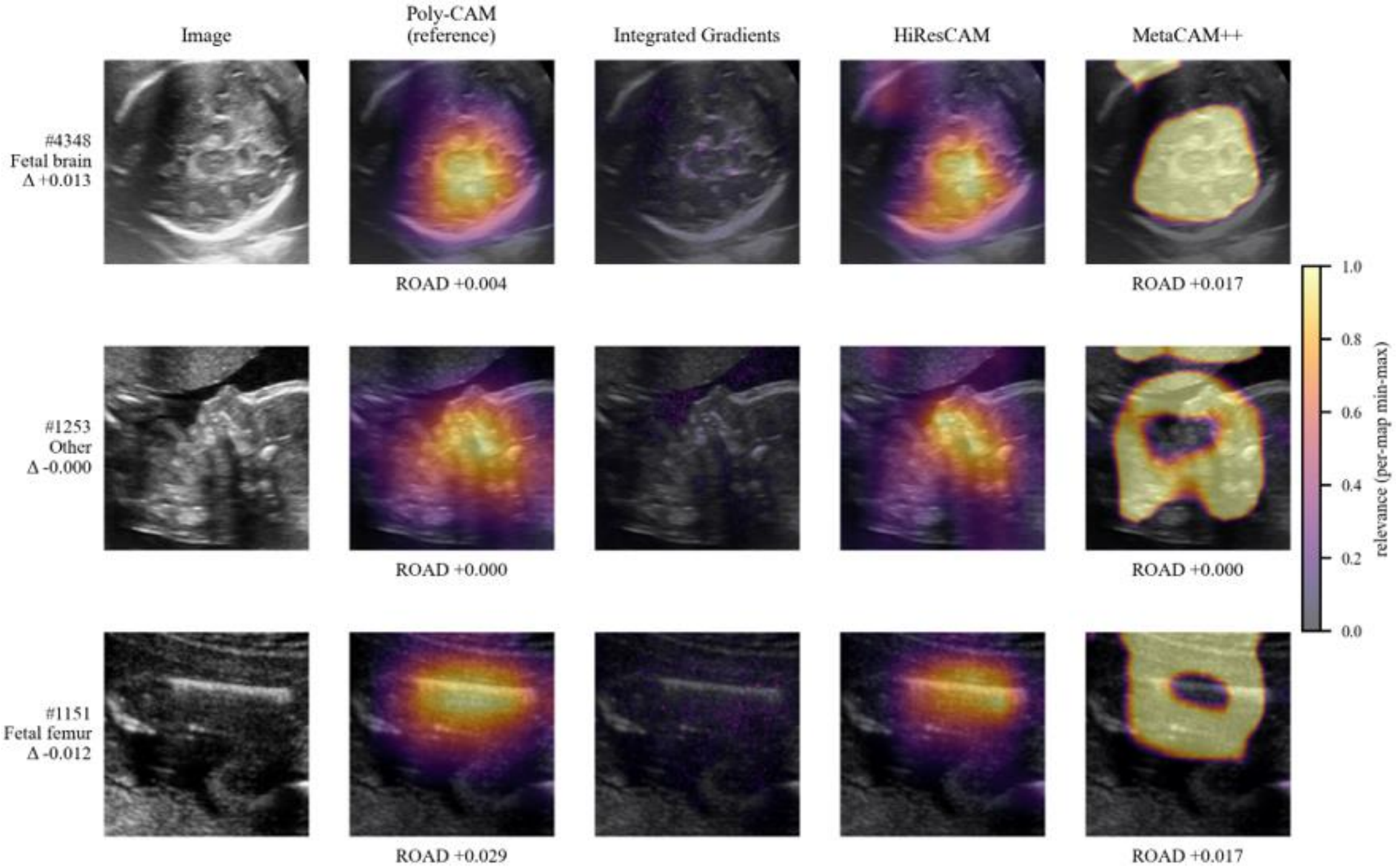

**Figure 4.** Fetal ultrasound test examples for DenseNet-121 (protocol P4), selected by the same percentile rule as Figure 3; the reference is Poly-CAM. MetaCAM++ maps are a forward pass of the reported CAM Aggregator Network checkpoint over the cached test-set component maps. The maps show which pixels each explanation ranks highest for the plane label and are not evidence of anatomical localization.

# Discussion

## Principal Findings

Across the 12 held-out backbone-protocol comparisons in Tables 2 and 3, MetaCAM++ clearly exceeded the strongest single CAM in 2 of 12 backbone-protocol comparisons (EfficientNet-B3 on ImageNetV2 and DenseNet-121 on fetal ultrasound). In 4 comparisons the difference could not be distinguished from zero, and in 6 MetaCAM++ was worse, including 5 of the 6 ImageNetV2 backbones. The DenseNet-121 ultrasound gain also shrank, and its CI included zero, when the configuration was chosen by validation alone. This pattern falls short of the consistent improvement seen in the in-sample analyses, which is the expected consequence of fitting a model to a metric on the images being scored.

The source of the component attribution maps is a potentially important determinant of learned aggregation performance. Although the ImageNet CAN checkpoints were evaluated using maps generated by their respective backbones, fitting relied on component maps generated using EfficientNet-B3. A learned aggregation function may depend on properties of its input maps, including their spatial resolution, activation distributions, and relationships across attribution methods. Applying that function to maps generated by a different classifier may therefore introduce a distribution shift. The observation that EfficientNet-B3 was the only backbone with a positive ImageNetV2 ROAD difference is compatible with this explanation, although the present design cannot establish a causal relationship. Backbone-specific refitting is needed to distinguish the effects of component-map provenance from differences in classifier architecture.

The relationship between the training objective and rank-based evaluation may help explain the observed behavior of MetaCAM++. During fitting, the soft mask determines the degree to which each pixel is replaced, and the loss additionally penalizes mask area and spatial variation. During evaluation, fixed proportions of pixels are selected according to their attribution ranks. A mask that effectively separates 2 broad regions may provide limited information about the relative ordering of pixels within each region. The near-binary outputs observed for several backbones may therefore be poorly suited to evaluation procedures requiring fine-grained pixel rankings.

The local-mean perturbation also preserves some information from the original image and may produce relatively small changes in classifier probabilities. The effect of this replacement procedure on explanation rankings was not independently quantified. Consequently, the observed ROAD values should be interpreted in the context of the specific perturbation procedure used. Evaluation with alternative imputation strategies would help determine whether the findings extend beyond the objective used during fitting.

Insertion and deletion AUCs were directionally consistent with ROAD on ImageNetV2 but showed greater disagreement on fetal ultrasound. For example, EfficientNet-B0 and Swin-T had more favorable insertion AUCs and less favorable deletion AUCs, whereas DenseNet-121 showed the opposite pattern. These findings indicate that conclusions about the relative performance of explanation methods can depend on the perturbation procedure and evaluation criterion.

The fine-tuned fetal plane classifiers performed similarly to one another on the test split (Table 4). Explanation faithfulness therefore differed between backbones with comparable classification performance, which supports evaluating explanation methods per classifier rather than assuming they transfer.

For medical imaging researchers, these findings illustrate the importance of specifying what an explanation is intended to represent and how it is evaluated. In fetal ultrasound plane classification, a spatially coherent attribution map may appear anatomically plausible even when its quantitative performance varies across perturbation metrics. Conversely, a higher perturbation-based score does not establish that the highlighted regions correspond to the anatomical structures used by clinicians. The present evaluation targeted the ground-truth class, including for incorrectly classified images, and therefore assessed evidence associated with a predefined class. Assessing explanations of erroneous model predictions, anatomical correspondence, and their usefulness to clinicians would require additional evaluation.

## Comparison With Previous Work

MetaCAM++ builds on MetaCAM [12], which reported improvements in perturbation-based faithfulness through consensus aggregation of multiple CAMs. MetaCAM++ extends this approach by learning interactions between component maps and estimating spatially varying aggregation weights. After fitting, CAN can aggregate previously computed maps without repeating the image-specific threshold search used in MetaCAM.

The complete explanation pipeline still requires generation of the component maps, and its computational cost relative to MetaCAM was not measured.

The 2 methods were evaluated using different perturbation procedures, and a direct comparison under a common experimental protocol was not conducted. The present results therefore do not establish an improvement over MetaCAM. Similarly, the absence of a simple averaging baseline prevents attribution of any observed improvement specifically to learned attention or spatial gating. Other ensemble approaches, such as CoDCAM for thermal medical images [31], also combine CAMs with fixed rules. Previous studies have trained masking models using classifier responses [14] or optimized spatial perturbation masks under explicit constraints [15]. The distinguishing feature of MetaCAM++ is its use of multiple precomputed attribution maps as inputs to a learned spatial aggregation function.

Different approaches to explanation evaluation, including deletion and insertion [30], retraining-based evaluation [32], and ROAD [13], make different assumptions about how the importance of image regions should be assessed. Furthermore, visually plausible maps can be insensitive to changes in the underlying model [33]. The disagreement between perturbation metrics observed in the ultrasound experiments reinforces the importance of evaluating learned explanations using complementary criteria, particularly when the fitting objective closely resembles the primary evaluation metric.

## Limitations

First, the in-sample protocols used the same images for aggregator fitting, hyperparameter selection, and evaluation. Consequently, these results do not establish generalization to unseen images. Second, the reported Swin-T ultrasound configuration was selected for its highest test ROAD, while the reported EfficientNet-B0 configuration was neither validation-best nor test-best. Validation-selected alternatives are presented in Table 3. Third, confidence intervals condition on a single fitted checkpoint and do not capture training variability. Repeated runs of the same configuration produced different test ROAD values. Fourth, for CAN fitting on ImageNet, component maps came from a cache shared by all backbones, whereas ImageNetV2 evaluation recomputed maps per backbone. Backbone-specific refits were not performed. Fifth, ROAD was the local-mean variant, and no true random-saliency baseline was measured. Sixth, the reported test-set classification metrics correspond to final-epoch classifier checkpoints rather than those used for attribution generation. Final-epoch classification metrics could not be verified for ResNet-50. Seventh, Swin-B was excluded from the primary held-out comparisons in Tables 2 and 3; its exploratory estimates are shown in Figure 2 for transparency. Finally, FETAL_PLANES_DB comes from 2 hospitals, and no reader study, localization reference standard, or clinical outcome was evaluated, so no claim about clinical usefulness can be made.

## Conclusions

MetaCAM++ uses a learned aggregation network to combine multiple attribution maps through cross-map attention and spatially varying weights. Across the evaluated classifiers, it did not consistently improve perturbation-based explanation faithfulness relative to individual attribution methods. The positive ImageNetV2 finding for EfficientNet-B3 coincided with matching component-map sources during fitting and evaluation, whereas the DenseNet-121 ultrasound finding varied across training runs. Insertion and deletion results further demonstrated that the relative performance of explanation methods can depend on the evaluation criterion.

These findings highlight the importance of backbone-specific component generation, independent model selection, repeated training, and complementary evaluation metrics when assessing learned saliency aggregation. Further investigation is required to establish whether the observed changes in perturbation-based faithfulness translate into more informative or clinically useful explanations for medical imaging.

## Data Availability

The datasets analyzed in this study are publicly available: ImageNet ILSVRC-2012 [18], ImageNetV2 [19], and FETAL_PLANES_DB [17].

## Abbreviations

AUC: area under the curve
CAM: class activation map
CAN: CAM Aggregator Network
CNN: convolutional neural network
LeRF: least relevant first
MoRF: most relevant first
ROAD: Remove and Debias

## Supplementary Material

Supplementary methods notes, Tables S1-S7, and Figures S1-S3, including in-sample ImageNet results, fetal ultrasound configuration sweeps, classifier validation results, data splits, secondary metrics, and fetal ultrasound examples.